\documentclass[sigconf,12pt]{acmart}

\makeatletter
\renewcommand{\@titlefont}{\sffamily\Huge\bfseries}

\renewcommand{\@authorfont}{\sffamily\Large}

\renewcommand{\@affiliationfont}{\sffamily\normalsize}
\makeatother

\setcopyright{none}
\renewcommand\footnotetextcopyrightpermission[1]{}

\AtBeginDocument{%
  }

\usepackage{latexsym}

\usepackage{enumitem}
\usepackage{balance}

\usepackage[T1]{fontenc}

\usepackage[utf8]{inputenc}

\usepackage{microtype}

\usepackage{graphicx}

\title{Financial Agents in the Wild: Architectures, Evaluation, and Open Challenges}
\author{Enrico Santus}
\email{esantus@bloomberg.net}
\affiliation{%
  \institution{Bloomberg}
  \city{New York City}
  \state{New York}
  \country{USA}
}

\author{Ioana Baldini}
\authornote{Corresponding author.}
\email{ibaldinisoar@bloomberg.net}
\affiliation{%
  \institution{Bloomberg}
  \city{New York City}
  \state{New York}
  \country{USA}
}

\begin{document}

\begin{abstract}
This tutorial provides a structured introduction to agentic systems and a critical overview of recent research on agents in finance. We first introduce the foundations and architectural patterns of modern agentic systems and then examine financial agent architectures, automated research pipelines for quantitative finance, and emerging approaches to benchmarking and live evaluation. The tutorial builds toward an expert panel bringing together researchers and practitioners to discuss open problems in evaluation, reliability, governance, reproducibility, and the appropriate limits of agent autonomy in finance. By connecting recent advances in agentic systems with methodological challenges specific to finance, the tutorial aims to help participants identify promising research questions and pursue new work at the intersection of agents and finance.
\end{abstract}


\pagestyle{empty}
\maketitle

\section{Motivation and Description}
Agentic AI is rapidly evolving from language-model interactions into systems that combine reasoning, planning, tool use, memory, code execution, and multi-agent coordination~\citep{yang2026wildagents}. These capabilities are increasingly applied to financial analysis, quantitative research, and decision support, but finance poses distinct challenges, including temporal validity, information leakage, non-stationarity, reproducibility, and realistic evaluation.

This \textbf{half-day tutorial} provides a concise introduction to agentic systems and a critical overview of recent research on financial agents. It covers foundational architectures and design patterns, applications to financial analysis and automated quantitative research, and finance-specific agent evaluation. Participants will gain an understanding of modern agentic architectures, the emerging landscape of financial agents and automated research workflows, and the challenges of evaluating agents under realistic financial conditions. The tutorial concludes with an interactive expert panel discussing open problems in reliability, evaluation, reproducibility, governance, and the appropriate scope of agent autonomy in finance.

\section{Tutorial Takeaways}
Participants will leave the tutorial with:

\begin{itemize}
\item An understanding of modern agentic systems, including reasoning, planning, tool use, memory, and multi-agent architectures.
\item A structured view of financial agents and automated quantitative research workflows.
\item Familiarity with agentic methods for financial research, from information retrieval and signal generation to modeling and validation.
\item A finance-specific perspective on agent evaluation, including temporal validity, information leakage, reproducibility, and bias.
\item Insight into open challenges in reliability, governance, evaluation, and agent autonomy.
\end{itemize}

\section{Part I: Foundations}
\medspace
\noindent \textbf{History and Definitions: }
Agentic systems have developed rapidly, progressing from relatively simple tool-using agents to systems capable of planning, iterative reasoning, memory, adaptive tool use, and coordination across multiple agents. This progress has expanded both the capabilities of individual agents and the complexity of the tasks and environments in which they can operate~\citep{wei2022chainofthought, wang2023selfconsistency, yao2023treeofthoughts,schick2023toolformer, Qu_2025,browsergym2025,zheng2025towardslifelong,ning2025surveywebagents,zhao2025llmbasedagenticreasoningframeworks}. Current research and industry efforts center on three central challenges: (1) making individual agents more capable through enhanced reasoning and planning~\cite{wei-etal-2025-plangenllms}; (2) improving collective performance through multi-agent coordination~\citep{dang2025multiagent, tian2025strongestllmmultiturnmultiagent, tran2025multiagentsurvey}; and (3) ensuring robustness and safety during deployment~\citep{chaos2025, Mohammadi2025, huang2024understandingplanning}. These challenges are particularly important as agents move from experimental settings toward specialized, high-stakes domains such as finance.

The first part of the tutorial introduces the foundations of agentic systems and establishes the terminology used throughout. We briefly trace the evolution from single-prompt LLM interactions to systems that incorporate reasoning, planning, tool use, memory, and iterative interaction with an environment. We then introduce the main architectural components and design patterns underlying modern agentic systems.

\medspace
\noindent \textbf{Agent Foundations: }
Researchers have developed advanced reasoning and planning techniques to enable increasingly autonomous decision-making.
Examples include task decomposition for complex goals~\citep{wang2025tdag, gabriel2024advancingagenticsystemsdynamic, liu2025toolplanner}, multi-plan generation and selection~\citep{parmar2025plangen}, iterative reflection loops that allow self-critique and revision~\citep{yuan2025agentr}, and memory-augmented planning for long-horizon tasks~\citep{shinn2023reflexion}. In parallel, the field is exploring how multiple LLM-based agents can collaborate or compete effectively, giving rise to \textit{multi-agent} orchestration strategies~\citep{dang2025multiagent, tian2025strongestllmmultiturnmultiagent, tran2025multiagentsurvey, fourney2024magentic}. This part of the tutorial covers architectural topologies (peer-to-peer, hierarchical), communication protocols, negotiation versus cooperation schemes, and fault-tolerance mechanisms for coordinating teams of agents.

\section{Part II: Agents in Finance}

The second part of the tutorial shifts from general-purpose agentic systems to their application in financial tasks.

\medspace
\noindent \textbf{Agentic Architectures:}
In finance, agentic systems are increasingly being developed as multi-step decision-support and trading systems that combine reasoning with data retrieval, specialized tools, memory, and execution. Early systems such as \textit{FinAgent}~\citep{zhang2024multimodalfoundationagentfinancial}, \textit{FinRobot}~\citep{zhou2024finrobotaiagentequity}, and \textit{FinMem}~\citep{yu2023finmemperformanceenhancedllmtrading} demonstrated how modular architectures can integrate financial data and domain-specific components to support tasks ranging from market analysis and equity research to trading decisions. Recent work has expanded to include multi-agent and multimodal architectures, in which specialized agents process different information sources, coordinate their analyses, and produce actionable financial decisions. For example, F$^2$Agent~\citep{liu2026f2agentfinancialfusionagentic} uses a hierarchy of specialized agents together with adaptive multimodal fusion to combine heterogeneous financial signals for trading. The tutorial uses these examples to illustrate key architectural choices and trade-offs among agent autonomy, specialization, and system complexity
~\citep{das2026nexusagenticframework,luo-etal-2026-qfinzero,miyazaki2026expertinvestmentteamsamultiagent}.

\medspace
\noindent \textbf{Financial Auto-research:}
This section of the tutorial focuses on auto-research pipelines for financial tasks. First, we examine general-purpose systems such as AlphaLab~\citep{hogan2026alphalabautonomousmultiagentresearch}, which automate the research cycle—from data exploration and experimental design to execution, evaluation, and accumulation of knowledge across experiments. We then examine finance-specific adaptations of this paradigm. For example, CogAlpha~\citep{liu-etal-2026-cognitive-alpha} and QuantaAlpha~\citep{han2026quantaalphaevolutionaryframeworkllmdriven} apply agentic and evolutionary search to quantitative research, supporting the generation, validation, and iterative refinement of financial signals and broader alpha-mining workflows. XAlpha~\citep{liu2026xalphamemorydrivenaiquant} similarly frames alpha discovery as an end-to-end research process, using persistent research memory and feedback from prior experiments to iteratively generate hypotheses, translate them into executable factors, validate their financial plausibility, and guide subsequent exploration. TS-Agent~\citep{ang2025structuredagentic} provides a complementary example in financial time-series modeling, using an iterative process of model selection, code refinement, and fine-tuning guided by structured knowledge and experimental feedback.

\medspace
\noindent \textbf{Evaluating Financial Agents:}
A substantial and rapidly growing body of work focuses on benchmarks and evaluation frameworks for general purpose and computer-use agents, measuring capabilities such as planning, tool use, task completion, robustness, and safety~\cite{webarena2024,swebench2024,drouin2024workarena,boisvert2024workarenaplusplus,huang2025crmarena,huang2025crmarenapro, browsergym2025,Mohammadi2025, ying2025agentsafebenchmarkingsafetyembodied,zhang2025agentsafetybenchevaluatingsafetyllm,venkit2025deeptrace}.
Recent work such as Agents’ Last Exam~\citep{sun2026agentsexam} signals a shift from general-purpose agent benchmarks toward evaluations grounded in economically valuable, long-horizon professional tasks with verifiable outcomes.

In this section of the tutorial, we survey the landscape of agent evaluation, with a focus on what it means to evaluate a financial agent reliably and why standard measures of agent performance are insufficient in the financial domain. 
For example, we review recent benchmarks that evaluate agents on increasingly realistic financial research tasks, multi-step analysis, retrieval, and tool use~\citep{bigeardFinanceAgentBenchmark2025, choiFinAgentBenchBenchmarkDataset2025, krumdickBizBenchQuantitativeReasoning2024,zengFinGAIAChineseBenchmark2025}. We highlight the shift toward live evaluation environments, in which agents are tested prospectively on information and market events as they become available, rather than retrospectively on fixed historical datasets~\citep{liTimeTravelCheating2025,jiangEvaluatingInvestmentLogic2026}. Such settings are particularly important in finance because they reduce the risk of contamination and look-ahead effects while providing a more realistic assessment of how agents behave under changing information, market conditions, and decision contexts.

We conclude by discussing why seemingly strong benchmark results may fail to translate into financial performance when evaluation protocols do not account for domain-specific sources of bias~\citep{kongEvaluatingLLMsFinance2026}. The goal is to provide participants with a finance-aware framework for evaluating not only whether an agent succeeds but whether that success remains valid under realistic financial conditions. This section leads into the interactive conversation with the expert panel.

\section{Part III: Expert Panel}
The tutorial concludes with an expert panel bringing together researchers and practitioners working at the intersection of AI and finance. The panel focuses on open problems that expose limitations of current agentic methods and introduce distinct technical and methodological challenges in finance.

Topics for discussion include:
\begin{itemize}
\item How should financial agents be evaluated under realistic, time-sensitive conditions?
\item What level of autonomy is appropriate for financial agents, and where is human oversight necessary?
\item How can financial agents remain reliable under changing markets, data, and information environments?
\item What are the main barriers to reproducible and trustworthy financial-agent research?
\item Which research problems must be solved before financial agents can move from promising demonstrations to reliable systems?
\end{itemize}

This session acts as a bridge between research and practice while providing an interactive forum for discussion with tutorial attendees.

\noindent \textbf{Panelists:}
We aim to bring together a diverse group of experts representing different backgrounds, institutions, and perspectives across research and practice. We have confirmed the following participants:
\begin{itemize}
    \item Songyun Duan (moderator) -- Head of Quant Research, BQuant, Bloomberg CTO Office
    \item Afsaneh Fazly -- AI Research Director, RBC Borealis
    \item Yongjae Lee -- Associate Professor, UNIST
    \item Stefano Pasquali -- Vice President, Domyn
    \item Dhagash Mehta -- Head of Applied AI, BlackRock
    \item Camilo Ortiz -- Head of AI Finance Engineering, Bloomberg
\end{itemize}

\section{Comparable Tutorials}
At KDD 2026 (\url{https://kdd2026.kdd.org/}), we organized a lecture-style tutorial on general-purpose agentic systems, entitled “Agents in the Wild: Where Research Meets Deployment”~\citep{yang2026wildagents}, with practical examples from finance and pharmaceutical discovery.
We also presented tutorials on agentic systems at the 2026 Machine Learning Summer School (New York, \url{https://cfe.columbia.edu/content/mlss2}). Independent of this tutorial proposal, a tutorial on generative AI for financial markets was presented at KDD 2026~\citep{iklassov2026genaifinancial}. 

The rapid growth of research on agentic systems, together with increasing interest in their application to finance, makes a focused tutorial on financial agents particularly timely. ICAIF is a natural venue for this discussion, bringing together the AI and finance communities needed to critically assess the opportunities, limitations, and research directions for financial agents.

\section{Tutorial Presenter Bios}
\noindent{\bf Dr. Enrico Santus} is a Principal Technical Strategist for QUANT NLP and Academic Engagement in Bloomberg's Office of the CTO. He has over 17 years of experience in developing and leading AI products across diverse domains, including technology, medicine, pharmaceuticals, fake news detection, and finance. He holds a PhD in Computational Linguistics from The Hong Kong Polytechnic University and has completed postdoctoral positions at SUTD and MIT. Enrico has authored over 70 conference and journal papers and organized numerous workshops (e.g., CMCL, GEM). In 2019 he was invited to speak about NLP at the White House and he co-authored two editions of AI and ML factsheets for the US Congress. 

\medspace

\noindent{\bf Dr. Ioana Baldini} is a Research Scientist on the AI Strategy \& Research team within Bloomberg's CTO Office, where she leads cross-functional collaborations and investigates emerging technologies to drive AI innovation across the organization. Prior to joining Bloomberg, she worked at IBM Research across multiple layers of the computational stack, including applied NLP, cloud infrastructure, and runtime systems for heterogeneous architectures. She earned her master’s and doctoral degrees from the University of Toronto and she has received the NSERC Canada Graduate Scholarship, the IBM Ph.D. Fellowship, the Canada Google Anita Borg Scholarship, and the IBM Research Division Award. She has presented tutorials at KDD'24, AAAI'25, NAACL'25, and FAccT'25.

\balance

\small
\bibliographystyle{ACM-Reference-Format}
\bibliography{main,fin_agent_eval}




\end{document}